\documentclass[11pt]{article}

\usepackage{acl}
\usepackage{times}
\usepackage{latexsym}
\usepackage[T1]{fontenc}
\usepackage[utf8]{inputenc}
\usepackage{microtype}
\usepackage{inconsolata}
\usepackage{graphicx}
\usepackage{tabularx}
\usepackage{booktabs}
\usepackage{soul}
\usepackage{enumitem}

\title{Introducing the Legislative and Parliamentary (L\&P) Submissions Corpus}

\author{
  \textbf{Sidney Wong\textsuperscript{1,4}},
  \textbf{Grace Fortune-Kelly\textsuperscript{1,4}},
  \textbf{Kristin Wilson\textsuperscript{2,4}},\\
  \textbf{Mackay Price\textsuperscript{3,4}} and
  \textbf{Patrick Hancock\textsuperscript{3,4}}
\\
  \textsuperscript{1}Centre for Sustainability Research, University of Otago\\
  \textsuperscript{2}School of Information Management, Victoria University of Wellington\\
  \textsuperscript{3}Department of Electrical, Computer, and Software Engineering, University of Auckland\\
  \textsuperscript{4}Te Pūnaha Matatini New Zealand's Centre of Research Excellence for Complex Systems\\
\\
  \small{
    \textbf{Correspondence:} \href{mailto:sidney.wong@otago.ac.nz}{sidney.wong@otago.ac.nz}
  }
}

\begin{document}
\maketitle
\begin{abstract}
    We introduce the Legislative and Parliamentary (L\&P) Submissions Corpus, comprising publicly available submissions to select committees from the New Zealand Parliament website. The corpus contains 915,655 submissions from 2008 onward, totalling 106.7 million words. We outline the corpus creation process and data quality measures. As one of the few channels for public participation in democracy, it offers a valuable resource for examining how people and organisations discuss issues of national importance, and for tracking how this mechanism has changed over time. We encourage users in adhering to the Māori Data Sovereignty Principles, the Māori Data Governance Model, and the CARE Principles for Indigenous Data Governance when using this corpus.
\end{abstract}

\section{Background and Motivation}

    A participatory democracy enables citizens to participate directly in decision-making across political and social institutions \citep{patemanParticipationDemocraticTheory1975}. In Aotearoa New Zealand, avenues include contacting Members of Parliament (MPs), petitioning, challenging regulations, seeking a referendum, voting, standing for office, or submitting to multi-party select committees \citep{NewZealandParliamenta}. With general elections held every three years, submissions remain a key consultation mechanism on proposed legislation \citep{NewZealandParliamentb}. Committees may invite written (in English or te reo Māori) and oral submissions, synthesising them into a summary report with a recommendation for Parliament. While submissions take varied forms, they generally provide comments and recommendations to select committees. During the 54\textsuperscript{th} Parliament (2023--2026), 20 committees have covered domains such as the environment and Māori affairs.
    
    Since August 2006, \href{[https://www.parliament.nz](https://www.parliament.nz)}{parliament.nz} has centralised bills, parliamentary business, and online submissions \citep{officeoftheclerk_report_2006}, replacing mail or in-person lodgement and publishing submissions publicly. In theory, all input is considered \citep{NewZealandParliamentb}, yet fragmented access to how submissions shape final advice or are excluded during the process impedes public scrutiny of democratic decision-making \citep{dreyer2021New}. As trust in government declines globally \citep{oecd2026trust}, interrogating these mechanisms is urgent. Bypassing committees under urgency \citep{muellerWheresFireUse2011,scarpello2026Authoritarian} restricts public input into law-making, while s~53 of the \textit{Fast-Track Approvals Act 2024}, a heavily contested statute \citep{hellmann2026Mobilising}, restricts public participation in project approvals.
    
    Our primary contribution is compiling the most comprehensive parliamentary corpus of select committee submissions to date to improve accessibility, accountability, and scrutiny. We also outline ethical considerations for using and releasing these data under the Māori Data Sovereignty Principles \citep{zotero-item-10246} and the Māori Data Governance Model \citep{kukutaiMaoriDataGovernance2023} within Aotearoa New Zealand.
    
\section{Related Works}
    
    Free and unrestricted access to government records is widely treated as a baseline requirement for democratic transparency \citep{janssenBenefitsAdoptionBarriers2012}, yet open data alone rarely delivers accountability without usable formats and clear governance \citep{matheusSystematicLiteratureStudy2020}. Within Aotearoa New Zealand, Hansard--the official transcript of parliamentary debates--is one of the few fully digitised parliamentary archives available, exemplified by the \textit{New Zealand Parliamentary Language Corpus} \citep{fordRethinkingLayPeoples2018}, an annotated archive that enables comparisons across speakers, parties, and time.
    
    While statutory texts are exposed via the New Zealand Legislation API\footnote{Kaiwhakawhanake Developer API: \href{[https://www.legislation.govt.nz/developer-api/](https://www.legislation.govt.nz/developer-api/)}{[https://www.legislation.govt.nz/developer-api/](https://www.legislation.govt.nz/developer-api/)}}, no comparable bulk interface exists for select committee submissions. Submissions must generally be retrieved individually, which impedes large-scale analysis and limits public trust when access remains fragmented \citep{janssenBenefitsAdoptionBarriers2012}. Although researchers have studied New Zealand's select committee process \citep{mccreanor1996Why,akmal2021Transparency}, openly reusable submission datasets remain largely absent from the literature.
    
    Parliamentary corpora have also supported low- and under-resourced language research; for example, Hansard reports have supplied transcribed spoken te reo Māori \citep{TeHikuMediaNgatautohetohereo2026}. Because select committee submissions record community-authored and bilingual perspectives absent from Hansard, releasing them under appropriate sovereignty and consent safeguards could expand language-technology resources and support equitable democratic analysis \citep{tryeHybridArchitectureLabelling2022,jamesLanguageModelsCodeswitch2022}. Accessing and using these language data must therefore follow the Māori Data Sovereignty Principles \citep{zotero-item-10246} and the Māori Data Governance Model \citep{kukutaiMaoriDataGovernance2023}.

\section{Corpus Construction}

    \begin{table}
        \footnotesize
        \centering
            \begin{tabularx}{\linewidth}{lX}
            \toprule
            Column & Description \\
            \midrule      
            file\_id & Original file name \\
            sc\_bill & Select committee and proposed bill (Item of business) \\
            date & Date when the submission was uploaded \\
            author & Name of the organisation or person making the submission \\
            comment & General comments \\
            recommendation & Advice on changes or next steps for the select committee \\
            page\_n & Number of pages \\
            \bottomrule
            \end{tabularx}
            \caption{Fields extracted from select committee submission documents.}
            \label{tab:columns}
    \end{table}

    We outline the data preprocessing, feature extraction, and postprocessing steps below, along with corpus evaluation, code availability, and data availability. Although this paper focuses on corpus construction, we report metrics to evaluate representativeness across the final records. First, we compare the number of available select committee reports with the total recorded count as a proxy for completeness.

\subsection{Data Preprocessing}

    We compiled raw submission data from publicly available pages covering the 49\textsuperscript{th} to 54\textsuperscript{th} Parliaments (approximately 2008 to present) using an automated retrieval script to download linked documents. The retrieved records comprised unstructured files, including images and PDFs. To parse submissions for the corpus, we extracted text recursively from source directories using \textsc{pypdf}. For multi-page submissions, we concatenated page-level strings using newline separators. We also filtered out hidden metadata files and unreadable documents (such as image files and scanned PDFs without an embedded text layer), and stripped invalid UTF-8 surrogate characters. To improve readability, we stripped HTML tags, collapsed line breaks and whitespace, and decoded common HTML entities before exporting the extracted text to UTF-8 encoded CSV files.

\subsection{Feature Extraction}

    To structure the extracted documents into analysable records, we applied a deterministic regular-expression pipeline to the raw text of each file. We segmented each record into item of business (\texttt{sc\_bill}), submitter name (\texttt{author}), comments (\texttt{comment}), and recommendations (\texttt{recommendation}) for select committees—the last of which typically states whether the submission supports or opposes the bill. We identified these fields using existing headers and section delimiters, treating each parsed submission as an individual record. Additional metadata, including page count (\texttt{page\_n}) and upload date (\texttt{date}), was extracted from boilerplate page footers. Because not all submissions contained a recommendation, we retained empty values for \texttt{recommendation}, but discarded records missing both comments and recommendations or all fields.

\subsection{Data Postprocessing}

    While extracting text from PDFs, we noted data quality issues, particularly in the metadata columns. For \texttt{sc\_bill}, extracted text often contained variants or partial strings\footnote{For instance, we observed 25 variants for the \textit{Petition of Hon Maryan Street and 8,974 others}.}. To standardise these values, we mapped records to canonical bill titles using the original filename (\texttt{file\_id}), which encodes the sitting parliament, a prefix identifying the select committee, submission type, and bill, and—where present—the submitter name. For example, \texttt{53SCJU\_EVI\_113397} (for the \textit{Conversion Practices Prohibition Legislation Bill}) decomposes into the 53\textsuperscript{rd} Parliament (\texttt{53}), the Justice Select Committee (\texttt{SCJU}), submission (\texttt{EVI}), and bill identifier (\texttt{113397}). We used this identifier to group records for the same bill. For reproducibility, we retain \texttt{file\_id} in the corpus and summarise the schema in Table~\ref{tab:columns}.

\subsection{Code and Data Availability}
\label{subsec:code_data}

    We will provide limited access to the L\&P submissions corpus following peer review under specific conditions discussed under Ethical Considerations.

\section{Evaluation}

    We retrieved 1,185,570 candidate submissions from the unstructured files. Following feature extraction and post-processing, we retained 915,655 distinct submissions. The final corpus comprises 106.7 million words, mostly in comments (79.9 million words) and the remainder in recommendations (26.9 million words) to select committees. For comparison, this is nearly double the size of the Hansard Corpus, which contained 57 million words of parliamentary debates \citep{fordRethinkingLayPeoples2018}. More importantly, it captures contributions from over 580,000 distinct organisations and individuals exercising their democratic rights.

    Table~\ref{tab:bills_submissions} summarises the distribution of bills and submissions across six parliamentary terms (1,060 bills and 915,371 bill submissions in total, plus 3 petitions with 284 submissions). While bill counts nearly triple from 86 in the 49\textsuperscript{th} Parliament to 256 in the 54\textsuperscript{th}, submission volume rises more than 140-fold, from 4,577 to 648,855. Average engagement per bill increases sharply from the 52\textsuperscript{nd} Parliament onward, climbing from fewer than 72 submissions per bill across the 49\textsuperscript{th} to 51\textsuperscript{st} Parliaments to 336.0 in the 52\textsuperscript{nd}, 784.8 in the 53\textsuperscript{rd}, and 2,534.6 in the 54\textsuperscript{th}. Consequently, the 54\textsuperscript{th} Parliament accounts for 70.9\% of all bill submissions despite representing less than a quarter (24.2\%) of the bills.

    \begin{table}
        \footnotesize
        \centering
            \begin{tabularx}{\linewidth}{cl*{2}{>{\centering\arraybackslash}X}}
            \toprule
            Parliament & Government & Bills & Submissions \\
            \midrule         
            49\textsuperscript{th} & 5\textsuperscript{th} Labour & 86 & 4,577 \\
            50\textsuperscript{th} & 5\textsuperscript{th} National & 131 & 9,402 \\
            51\textsuperscript{st} & 5\textsuperscript{th} National & 170 & 11,442 \\
            52\textsuperscript{nd} & 6\textsuperscript{th} Labour & 192 & 64,521 \\
            53\textsuperscript{rd} & 6\textsuperscript{th} Labour & 225 & 176,574 \\
            54\textsuperscript{th} & 6\textsuperscript{th} National & 256 & 648,855 \\
            \midrule
            Petitions & - & 3 & 284 \\
            \bottomrule
            \end{tabularx}
            \caption{Number of bills and submissions in the corpus by Parliament and Government.}
            \label{tab:bills_submissions}
    \end{table}

    \begin{table*}
        \footnotesize
        \centering
        \begin{tabularx}{\linewidth}{c>{\raggedright\arraybackslash}l*{3}{>{\centering\arraybackslash}X}}
            \toprule
            Parliament & Bill & Baseline & Corpus & $\Delta$ (\%) \\
            \midrule         
            53\textsuperscript{rd} & Fisheries Amendment Bill & 15,324 & 14,740 & -3.81\% \\
            54\textsuperscript{th} & Regulatory Standards Bill & 162,900 & 152,779 & -6.21\% \\
            54\textsuperscript{th} & Legislation (Definitions of Woman and Man) Amendment Bill & 39,593 & 36,221 & -8.52\% \\
            51\textsuperscript{st} & Conservation Amendment Bill & 18,096 & 16,326 & -9.78\% \\
            53\textsuperscript{rd} & Conversion Practices Prohibition Legislation Bill & 106,002 & 94,103 & -11.23\% \\
            54\textsuperscript{th} & Principles of the Treaty of Waitangi Bill & 300,634 & 264,784 & -11.92\% \\
            53\textsuperscript{rd} & Therapeutic Products Bill & 16,741 & 14,576 & -12.93\% \\
            54\textsuperscript{th} & Fast-track Approvals Bill & 25,810 & 20,697 & -19.81\% \\
            52\textsuperscript{nd} & Abortion Legislation Bill & 20,767 & 12,683 & -38.93\% \\
            52\textsuperscript{nd} & End of Life Choice Bill & 39,269 & 13,169 & -66.46\% \\
            \bottomrule
        \end{tabularx}
        \caption{Submission counts for the ten highest-volume New Zealand parliamentary bills in the L\&P corpus compared against baseline totals, ordered by percentage difference ($\Delta$). Baseline figures combine advice and submission counts.}
        \label{tab:bills}
    \end{table*}

    \begin{table*}
        \footnotesize
        \centering
        \begin{tabularx}{\linewidth}{c>{\raggedright\arraybackslash}l*{3}{>{\centering\arraybackslash}X}}
            \toprule
            Parliament & Bill & Comments & Mean $cos(\theta)$ & Median $cos(\theta)$ \\
            \midrule
            49\textsuperscript{th} & Marine and Coastal Area (Takutai Moana) Bill & 2,158 & 0.659 & 0.660 \\
            50\textsuperscript{th} & Marriage (Definition of Marriage) Amendment Bill & 1,536 & 0.602 & 0.597 \\
            52\textsuperscript{nd} & End of Life Choice Bill & 13,175 & 0.730 & 0.729 \\
            53\textsuperscript{rd} & Conversion Practices Prohibition Legislation Bill & 94,072 & 0.692 & 0.682 \\
            54\textsuperscript{th} & Principles of the Treaty of Waitangi Bill & 264,712 & 0.806 & 0.825 \\
            \bottomrule
        \end{tabularx}
        \caption{Comment counts and cosine similarity ($\cos(\theta)$) for the highest-volume bill per Parliament in the L\&P corpus, ordered by parliamentary term.}
        \label{tab:bill_cosine_summary}
    \end{table*}

    As shown in Table~\ref{tab:bills}, larger percentage discrepancies between recorded and corpus counts do not simply scale with total submission volume; instead, they cluster by parliamentary term. High-volume bills in recent Parliaments generally retain most of their recorded submissions in the corpus, with most bills from the 53\textsuperscript{rd} and 54\textsuperscript{th} Parliaments showing modest drops from -3.81\% (\textit{Fisheries Amendment Bill}) to -19.81\% (\textit{Fast-track Approvals Bill}). Even the largest bill by recorded volume, the \textit{Principles of the Treaty of Waitangi Bill} (300,634 recorded submissions), has a moderate difference of -11.92\%. By contrast, the steepest percentage drops occur in the 52\textsuperscript{nd} Parliament: the \textit{End of Life Choice Bill} (-66.46\%) and the \textit{Abortion Legislation Bill} (-38.93\%).

\section{Future Work}

    This paper introduces the Legislative and Parliamentary (L\&P) submissions corpus and preliminary approaches to validating it. As shown in Table~\ref{tab:bills}, coverage gaps are concentrated in earlier parliamentary terms rather than driven solely by high submission counts. Although coverage varies by bill, the corpus is a valuable resource for evaluating democratic processes. More importantly, the exponential rise in both bills and submissions shows changes in how select committees are used and how the public engages with the submission process. In response to high submission volumes, select committees have begun to consolidate or exclude similar submissions. This growth raises whether existing processes remain fit for purpose and whether genuine attempts to participate in law-making are being erased. This corpus provides a basis for examining such questions.

    As an example, Table~\ref{tab:bill_cosine_summary} reports submission counts and cosine distances across five New Zealand parliamentary bills from the 49\textsuperscript{th} to 54\textsuperscript{th} Parliaments. Both submission volume and semantic dispersion generally increase over time, rising from 1,536 comments (mean = 0.602, median = 0.597) for the \textit{Marriage (Definition of Marriage) Amendment Bill} to 264,712 comments (mean = 0.806, median = 0.825) for the \textit{Principles of the Treaty of Waitangi Bill}. Although these results suggest growing text diversity, whether this reflects the exponential increase in submissions remains unclear. Even when a submission is templated or machine-generated, it can still reflect views held by people or groups. Future work should examine machine-generated submissions, as widespread templates and LLM-assisted evidence have produced high rates of near-duplicates. 
    
    Submission counts alone indicate little about how many people hold a view or the weight given to it in the legislative process. The corpus provides an opportunity to look beyond submission counts to examine whose perspectives are represented and how concerns about proposed legislation are framed \citep{hellmann2026Mobilising}. For example, do the same concerns arise across successive bills addressing similar issues, and do the ways in which people or organisations propose to address them change over time? Reading submissions alongside select committee reports and successive versions of legislation may also offer insight into how Parliament responds to these concerns and which proposed responses ultimately find their way into legislation. More broadly, such research could contribute to out understanding of the relationship between public participation and parliamentary decision-making, including by examining whose ideas are reflected in legislation and the extent to which this depends on how often, and by whom, they are proposed.

\section*{Limitations}

    Establishing a definitive ground-truth submission count is not possible from publicly available parliamentary records alone, as the baseline mixes record types from the parliamentary website. In the L\&P corpus, the baseline measure (as shown in Table \ref{tab:bills}) conflates submissions with advice, so it cannot establish a clean denominator for coverage or attrition. Select committee moderation further obscures the true count: over 4,000 submissions to the Social Services and Community Committee on the \textit{Legislation (Definition of Woman and Man) Amendment Bill} (roughly 10\% of the total) were reportedly excluded over ``personal, private, or medical information about a third party'' \citep{WhatsGoingAll}, while some redacted copies were later admitted. Feature extraction procedures add a third layer of uncertainty because the pipeline is biased toward machine-readable text over handwritten or scanned material. Together, unknown baselines and computational approaches means the total number of submissions for any bill is an approximation rather than a ground-truth measure.

\section*{Ethical Considerations}

    This corpus includes personal information, such as the names of the submitter or the organisation. While such information could be removed, content within the individual submissions can contain information about the individuals, organisations or the wider communities from which they come from or represent, which makes `true' anonymisation difficult. The risks of reidentification and subsequent harm may be especially pronounced for groups which face discrimination and marginalisation. This corpus contains submission on sensitive topics such as abortion (\textit{Abortion Legislation Bill}), gender identity (\textit{Legislation (Definitions of Woman and Man) Amendment Bill}) and Māori-Crown relationships (\textit{Principles of the Treaty of Waitangi Bill}). The corpus likely includes submissions from individuals and groups that are most directly affected by these bills, and therefore, most at risk of discrimination and marginalisation. 
    
    The risk of reidentification and potential harm likely adds more tension for people and organisations which must balance the desire to be heard with that of being exposed to further discrimination and harm. Compounding this, submitters likely have little awareness of or control over how their contributions may be subsequently used. Parliamentary submission guideline states that ``submissions are publicly released and published to the Parliament Website'' \citep{NewZealandParliamentb}. Little context is provided to potential submitters about how their submissions may be used for secondary purposes. This raises ethical concerns regarding how their data will be subsequently used, who will benefit from such use and who will carry in the risks. This is problematic because most often it is the communities from which the data are derived that bear the risks of research, while researchers and other uses of the data tend to accumulate its benefits \citep{kukutaiMaoriDataGovernance2023}. 
    
    Ethical implications in using the L\&P submissions corpus is dependent how the data will be used by researchers. The unbridled access and commercialisation of Indigenous language data by large corporations without reciprocal benefit sharing can perpetuate forms of digital colonisation \cite{KeeganDataSovereignty2021}. The principles of Māori Data Sovereignty \citep{zotero-item-10246} and the Māori Data Governance Model \citep{kukutaiMaoriDataGovernance2023} provides foundations to engage with these ethical challenges. Central to Māori Data Sovereignty and Governance is the recognition that individuals and communities retain the rights and interests over their data, including how (and when) those data are collected, interpreted and (re)used. Ideally, this would necessitate meaningful partnership with the communities from whom data were collected, ensuring that they can exercise autonomy in shaping decisions at all stages of these research process.
    
    However, given the diversity of individuals and communities represented within this corpus, determining how and whose rights and interests can be meaningfully upheld presents practical and philosophical challenges. The nature and extent of engagement will also depend on the purpose and potential implications of the proposed research. Reflecting on the purpose of the research and the potential voices which may be spotlighted or marginalised through the research may be a useful starting point to consider which communities should be engaged with. Researchers must also critically think through how the data will actually benefit the communities from which the information was derived and contribute towards the aspirations of the communities (Pou 3, 4, 6 of the Māori Data Governance Model). Importantly, the aspirations of communities can only be determined by those communities themselves, and not external researchers or practitioners. And so, engagement with the communities from which the data are derived is essential. In developing their research, we encourage users of the corpus to reflect on the following questions:

    \begin{itemize}
        \item{Which communities are likely to be most affected by or represented in the data?}
        \item{Are there individuals or organisations within your institution or network that could help guide engagement with these groups, or, at the very least, guide the analysis and interpretation of data?}
        \item{Who stands to benefit from the research and how might it meaningfully contribute to the aspirations of the communities from which the data were drawn?}
        \item{What individual and collective harms could arise from the analysis and dissemination of the data and how could they be mitigated?}
    \end{itemize}
    
    These questions are intended as starting points for ongoing ethical reflection and are in no way an exhaustive list of considerations. We encourage researchers seeking to use this corpus to engage with the following resources on ethical research practice: Māori Data Sovereignty Principles \citep{zotero-item-10246}, Māori Data Governance  Model \citep{kukutaiMaoriDataGovernance2023}, and CARE Principles for Indigenous Data Governance \citep{carrollCAREPrinciplesIndigenous2020}.

\section*{Acknowledgments}

    We would like to thank Hassan Mustafa (Victoria University of Wellington) for supporting us in the development of the L\&P submissions corpus. We would like to acknowledge Te Pūnaha Matatini postdoctoral fellowship for enabling the Modelling for Impact Hub to conduct this work.
    
\bibliography{references}

%\appendix

%\section{Example Appendix}
%\label{sec:appendix}

\end{document}